\documentclass[conference]{IEEEtran}
\IEEEoverridecommandlockouts

\usepackage{cite}
\usepackage{amsmath,amssymb,amsfonts}
\usepackage{graphicx}
\usepackage{textcomp}
\usepackage{xcolor}
\usepackage{booktabs}
\usepackage{multirow}
\usepackage{array}
\usepackage{url}
\usepackage{algorithm}
\usepackage{algpseudocode}
\usepackage[caption=false,font=footnotesize]{subfig}
\usepackage{tikz}
\usetikzlibrary{arrows.meta}
\newlength{\pcaunit}
\definecolor{pcarobot}{RGB}{128,160,235}
\definecolor{pcahuman}{RGB}{242,228,142}
\definecolor{teaseyellow}{RGB}{255,227,8}

\newcommand{\figcaptionfont}{\small}
\makeatletter
\let\IEEE@makecaption\@makecaption
\long\def\@makecaption#1#2{\begingroup
  \ifx\@captype\@IEEEtablestring\else\let\footnotesize\figcaptionfont\fi
  \IEEE@makecaption{#1}{#2}\endgroup}
\makeatother

\usepackage{graphics} 
\usepackage{epsfig} 
\usepackage{amsmath} 
\usepackage{amssymb}  

\usepackage[utf8]{inputenc} 
\usepackage[T1]{fontenc}    

\usepackage[dvipsnames]{xcolor}
\usepackage{booktabs}       
\usepackage{amsfonts}       
\usepackage{nicefrac}       
\usepackage{microtype}      

\usepackage{booktabs} 
\usepackage{multirow}
\usepackage{pifont}
\usepackage{setspace}
\usepackage{comment}
\usepackage{algorithm}

\usepackage{verbatim}
\usepackage{caption}
\usepackage{wrapfig}
\usepackage{svg}
\usepackage{mathabx}
\usepackage{subcaption}
\usepackage{enumitem}
\usepackage{color,soul}
\usepackage{xfakebold}
\usepackage{balance}

\setul{0.5ex}{0.3ex}
\definecolor{grey}{rgb}{.80,.80,0.80}
\setulcolor{grey}

\definecolor{darkblue}{RGB}{0,0,180}
\usepackage{hyperref}
\hypersetup{
    colorlinks=true,
    linkcolor=darkblue,
    filecolor=darkblue,
    urlcolor=darkblue,
    citecolor=darkblue,
}

\def\BibTeX{{\rm B\kern-.05em{\sc i\kern-.025em b}\kern-.08em
    T\kern-.1667em\lower.7ex\hbox{E}\kern-.125emX}}
\begin{document}

\title{\LARGE \bf
Mix and Match: Amplifying Human Demonstrations with Mixed-Embodiment Data
}

\author{Hanzhang Fang$^{1,2,*}$, Omar Rayyan$^{1}$,
Erdem B{\i}y{\i}k$^{3}$, and Yuchen Cui$^{1}$%
\thanks{$^{1}$Department of Computer Science,
UCLA.}%
\thanks{$^{2}$Department of Electrical and Computer Engineering,
UCLA.}%
\thanks{$^{3}$Department of Computer Science,
University of Southern California.}%
\thanks{$^{*}$Corresponding author.}}

\IEEEaftertitletext{

\setlength{\pcaunit}{0.42715\textwidth}

\begin{center}
\begin{tikzpicture}
    \node[anchor=south west,inner sep=0] (img) at (0,0) {\includegraphics[width=\textwidth]{figures/tease.pdf}};
    \begin{scope}[x={(img.south east)},y={(img.north west)}]
        \node[anchor=south west,inner sep=0] at (0.0407,0.9172) {\includegraphics[width=0.19935\textwidth]{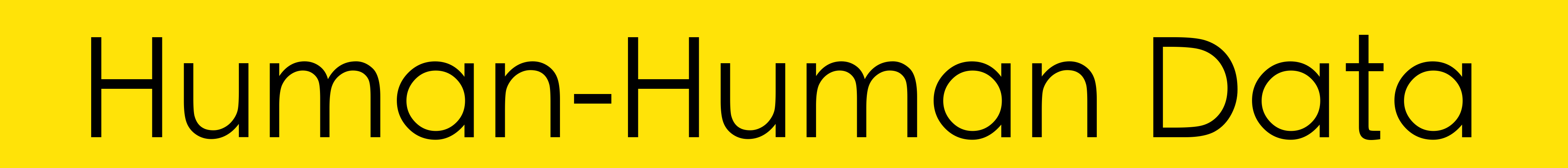}};
    \end{scope}

\end{tikzpicture}

\captionof{figure}{\textbf{Mix and Match Overview.} The framework jointly learns from human-only, robot-only, and mixed-embodiment demonstrations for bimanual manipulation. In mixed demonstrations, a human performs one side of the task while a robot performs the other, coupling both embodiments within the same execution. This bridge data connects scalable human experience with robot-specific action supervision, enabling more sample-efficient adaptation to robot control.}\label{fig:teaser}
\end{center}
\vspace{1em}
}

\maketitle
\begin{abstract}

Imitation learning for robot manipulation faces a fundamental data tradeoff. Human demonstrations are cheap and scalable but lack labels in the robot's action space, whereas teleoperated robot demonstrations provide exact action supervision at a much higher collection cost. Existing approaches typically collect these domains separately, leaving the correspondence between human and robot behavior to be inferred during learning. We introduce \emph{mixed-embodiment demonstrations} as bridge data to enable more sample-efficient deployment-stage adaptation from human demonstrations to robot control. By coupling human and robot behavior within the same bimanual execution, mixed demonstrations provide direct cross-embodiment supervision that is absent when the two domains are collected independently. Across three real-world bimanual manipulation tasks, our \emph{Mix and Match} pipeline consistently outperforms comparable combinations of independently collected human and robot demonstrations, improving task success by 35 percentage points on average. We further show that mixed data sustains strong performance with substantially less human-only data and improves adaptation from human-pretrained policies. Together, these results demonstrate that a small amount of mixed-embodiment data can effectively bridge scalable human experience and robot-specific control. Supplementary videos are available on our website: \href{https://mixed-embodiment.github.io}{mixed-embodiment.github.io}.

\end{abstract}
 
\section{Introduction}

Imitation learning has become a standard approach for robot manipulation, enabling policies to learn complex visuomotor behaviors directly from demonstrations~\cite{zhao2023act,chi2023diffusion,chi2024umi}. Its success, however, remains strongly dependent on the amount and diversity of available training data~\cite{belkhale2024data,li2025train,kulkarni2026learning}. While robot demonstrations provide direct supervision in the target action space, collecting them requires physical hardware and teleoperation, making them expensive and slow to scale. Large-scale distributed data collection efforts~\cite{walke2023bridgedata,khazatsky2024droid,openx2024} illustrate the substantial infrastructure and coordination required to acquire diverse robot data.

Human demonstrations, by contrast, are far easier to scale but do not provide direct supervision in the robot's action space. They require no robot hardware during collection and can be gathered from non-expert demonstrators. Recent work shows that scaling such human experience improves transfer to robot manipulation, with performance increasing as the amount of human pretraining data grows~\cite{dyna2026dyna2,kareer2025emergence,zhu2026emma,zheng2026egoscale}. However, transferring this experience to a target robot still requires robot-specific data to bridge the embodiment gap, making sample-efficient adaptation a core challenge.

This challenge has motivated many approaches for transferring knowledge from human demonstrations to robot control, including shared representations~\cite{wang2023mimicplay,xu2023xskill,zakka2022xirl}, aligned action spaces~\cite{chi2024umi,ren2025motiontracks,lepert2025phantom,liu2025immimic,belkhale2023hydra}, joint training on human and robot data~\cite{kareer2024egomimic,tao2025dexwild,qiu2025humanoid}, and gaze and gesture cues~\cite{tay2026intent,lin2023gesture}. However, these methods rely on human and robot demonstrations collected in separate executions, leaving the correspondence between embodiments to be inferred during learning.

In this work, we introduce \emph{mixed-embodiment demonstrations} for bimanual manipulation, in which a human and a robot jointly execute the same task. Observing both embodiments within a shared execution directly couples human and robot behavior under the same task state and temporal context, while also capturing how human behavior adapts to the robot's motion and physical constraints. We treat this mixed experience as \emph{bridge data}, providing an intermediate source of supervision for more sample-efficient adaptation from human demonstrations to robot control.

We instantiate this idea in \emph{Mix and Match}, a pipeline that jointly learns from human, mixed-embodiment, and robot demonstrations. We evaluate the role of mixed data in three settings. First, we ask whether mixed demonstrations improve performance when the amount of human and robot experience is held constant. Second, we test whether mixed data reduces the amount of human-only data needed to achieve the same policy success rate. Third, we study mixed demonstrations as an adaptation signal for fine-tuning human-pretrained policies toward robot control.

Our contributions are three-fold:
\begin{enumerate}
    \item We introduce mixed-embodiment demonstrations as a source of cross-embodiment supervision and develop \emph{Mix and Match}, a pipeline for jointly learning from human, mixed, and robot data.

    \item We show through matched-budget experiments that mixed demonstrations yield an average 35-percentage-point improvement in success rate under a small, fixed budget of human and robot trajectories.

    \item We demonstrate that mixed data enables more sample-efficient human-to-robot adaptation, improving fine-tuning from human-pretrained policies and reducing reliance on large human-only datasets.
\end{enumerate}

\section{Related Work}

\subsection{Imitation Learning for Robot Manipulation}

Imitation learning enables robot policies to learn complex visuomotor behaviors from demonstrations~\cite{zhao2023act,chi2023diffusion,zhao2025aloha}. Performance depends not only on policy architecture, but also on demonstration quality, collection modality, and dataset composition~\cite{mandlekar2022what,belkhale2024data,li2025train,saxena2025what}. Prior work has therefore explored mixing heterogeneous data sources~\cite{hejna2025remix,cheng2025generalizable,ghosh2024octo}. We similarly focus on data composition, but introduce mixed human--robot demonstrations while keeping Action Chunking with Transformers (ACT)~\cite{zhao2023act} fixed as the policy backbone.

\subsection{Learning Robot Policies from Human Demonstrations}
While human demonstrations are highly scalable, they provide no direct supervision in the robot action space. Prior work has therefore explored how to transfer human experience to robot control, using human demonstrations for high-level guidance~\cite{wang2023mimicplay}, cross-embodiment representations~\cite{xu2023xskill,zakka2022xirl}, or video--language rewards~\cite{sontakke2023roboclip}. Other approaches instead seek cheaper robot-compatible supervision through portable interfaces~\cite{chi2024umi,wu2024gello}, exoskeletons~\cite{rayyan2026teledex,zhu2026dexexo,fang2024airexo}, hand-capture systems~\cite{wang2024dexcap,tao2025dexwild}, embodiment-agnostic motion cues~\cite{xu2025flow,lin2024flowretrieval,hong2026hand}, or latent-action models that infer actions from unlabeled video~\cite{liang2026clam,huang2026cross}.

Recent methods co-train human and robot demonstrations within a single policy~\cite{kareer2024egomimic,tao2025dexwild,qiu2025humanoid}, making cross-embodiment alignment a central challenge. Prior work addresses this through visual normalization~\cite{kareer2024egomimic}, shared motion representations~\cite{ren2025motiontracks}, edited human videos~\cite{lepert2025phantom}, keypoint interfaces~\cite{haldar2025point}, trajectory retargeting~\cite{liu2025immimic,liu2026egoengine,zhou2025you}, domain adaptation~\cite{punamiya2025egobridge}, or paired human--robot recordings~\cite{xie2026human2robot}. Our approach instead collects human and robot behavior together within the same task execution. We then train on human, mixed, and robot demonstrations using only 3D positions and a coordinate transformation.

\subsection{Human-in-the-Loop Learning and Collaboration}
Humans can teach interactively throughout learning~\cite{baraka2026human}, by intervening during execution to yield trajectories with interleaved human- and robot-controlled segments~\cite{liu2023robot,korkmaz2025mile}, or by giving preferences and other feedback~\cite{biyik2018batch,biyik2022learning}. Most human--robot collaboration work targets joint execution at deployment, e.g., shared autonomy~\cite{Cui_2023,liu2025casper} or learning to coordinate with a human partner from human--human data~\cite{wang2022cogail}; we use collaboration only during data collection and deploy an autonomous bimanual policy.
Closest to us, MonoDuo~\cite{bajamahal2026monoduo} collects bimanual data with one robot arm and a human collaborator, but converts it into synthetic robot--robot data for a bimanual robot. We instead keep $HH$, $HR/RH$, and $RR$ episodes as distinct modalities and ask whether a small amount of mixed data makes large human datasets more useful for the robot policy.
\begin{figure*}[t]
    \centering
    \includegraphics[width=\textwidth]{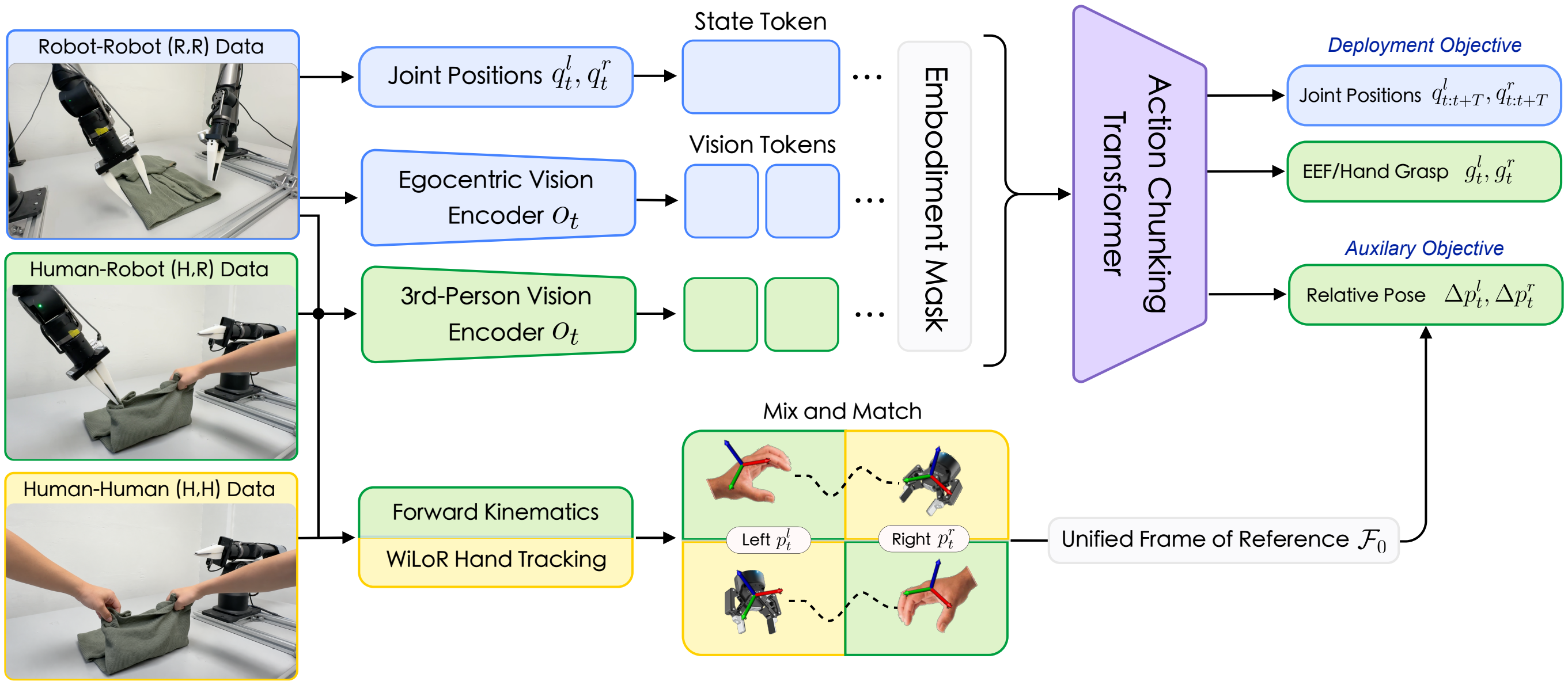}
    \caption{\textbf{System architecture.}
    A shared ACT policy predicts robot joint-action chunks
    (supervised on robot sides only) and an auxiliary
    relative pose target (supervised on all embodiments).}
    \label{fig:architecture} 
    \vspace{-0.2cm}
\end{figure*}

\section{Our Method}

Mix and Match jointly trains on human-only, mixed-embodiment, and robot-only demonstrations. Human wrist and robot end-effector trajectories are expressed in a shared spatial frame, while the robot demonstrations provide the joint-action supervision. This enables a single policy to learn from all three data sources while retaining robot control targets.

\subsection{Problem Setup}
\label{sec:problem}

We consider four bimanual demonstration types based on whether the left and right manipulators are human ($H$) or robot ($R$): $HH$, $HR$, $RH$, and $RR$. We group the two mixed configurations ($HR$ and $RH$) into a single mixed source $M$, yielding three datasets: $\mathcal{D}_{HH}$, $\mathcal{D}_{M}$, and $\mathcal{D}_{RR}$. While standard human--robot co-training learns from independently collected human and robot demonstrations ($\mathcal{D}_{HH}$ and $\mathcal{D}_{RR}$), Mix and Match additionally trains on mixed-embodiment demonstrations ($\mathcal{D}_{M}$).

\subsection{Multimodal Data Collection and Processing}
\label{sec:data}

We collect all demonstrations in the same workspace at 15 Hz, synchronized within 50 ms. Human-only demonstrations are performed directly by the demonstrator, robot-only demonstrations via teleoperation, and mixed demonstrations by having the human act on one side while teleoperating the robot on the other. Every demonstration records a fixed birds-eye-view RGB stream; robot sides additionally record joint states and wrist-camera RGB, while human sides record birds-eye-view depth.

To supervise all embodiments in a shared space, we extract a 3D position and binary grasp state for each side in a common workspace frame $\mathcal{F}_0$ centered midway between the two robot bases. For each robot side, we compute the end-effector position via forward kinematics mapped into $\mathcal{F}_0$ and threshold the gripper signal for the grasp state. For each human side, we locate the wrist with WiLoR~\cite{potamias2025wilor}, recover its 3D position from the median depth of nearby pixels and camera intrinsics, and apply a calibrated rigid transformation into $\mathcal{F}_0$; we obtain the grasp state by thresholding the fingertip-to-knuckle distance ratio from WiLoR landmarks.

Combining both sides gives an 8D target at time $t$,
\begin{equation}
\mathbf{p}_t =
[\mathbf{p}_t^l,\,g_t^l,\,\mathbf{p}_t^r,\,g_t^r],
\label{eq:pose}
\end{equation}
where $\mathbf{p}_t^i\in\mathbb{R}^3$ is the position and $g_t^i\in\{0,1\}$ is the grasp state of the left ($i=l$) and right ($i=r$) manipulator. We refer to $\mathbf{p}_t$ as the \emph{pose target} (without orientation), giving every demonstration the same target format regardless of embodiment.

\subsection{Mixed-Embodiment ACT Policy}
\label{sec:policy}

We build the \emph{Mix and Match} pipeline on ACT~\cite{zhao2023act} and EgoMimic's human--robot co-training approach~\cite{kareer2024egomimic}. A single policy $\pi_\theta$ is trained across human-only, mixed, and robot-only demonstrations, as shown in Fig.~\ref{fig:architecture}.

The available inputs and supervision depend on the embodiment of each side. Human sides provide visual observations and spatial supervision, while robot sides additionally provide joint states and joint-action supervision.

The policy takes camera observations $\mathbf{o}_t$ together with the robot joint states $\mathbf{q}_t^i$ of each robot side $i$. A binary embodiment mask indicates which sides are robot arms; it gates the joint-state input and the joint-action supervision. Camera observations are processed by a shared visual encoder and ACT backbone. With chunk length $K$, the policy predicts the joint actions $\mathbf{a}_{t+1:t+K}^i$ of each robot side for control, and an auxiliary sequence of relative position and grasp targets for both sides. The pose target $\mathbf{p}_t$ is used only for supervision, not as a policy input.

\smallskip
\noindent\textbf{Supervision across embodiments.}
The auxiliary position target is defined relative to the start of each action chunk,
\begin{equation}
\Delta\mathbf{p}_{t,k}^i
=
\mathbf{p}_{t+k}^i-\mathbf{p}_t^i,
\qquad k=1,\ldots,K,
\label{eq:relative_pose}
\end{equation}
while the grasp states $g_{t+k}^i$ are predicted directly. Using relative motion reduces the need to align the absolute human and robot position distributions before co-training.

This target is available for both sides in every demonstration: $HH$ supervises both human wrists, $HR/RH$ supervises one human wrist and one robot end effector, and $RR$ supervises both robot end effectors. Joint-action supervision is applied only to robot arms, and is therefore absent for $HH$, applied to one arm for $HR/RH$, and to both arms for $RR$.

\smallskip
\noindent\textbf{Joint training.}
Following EgoMimic~\cite{kareer2024egomimic}, we draw one batch from each active data source at every training step. We denote the active sources by $\mathcal{E}\subseteq\{HH,M,RR\}$. Each training sample contains observations at a randomly selected timestep and the corresponding $K$-step target sequences.

For each source $s\in\mathcal{E}$, the loss is
\begin{equation}
\mathcal{L}_s =
\lambda_{\mathrm{pose}}\mathcal{L}_{\mathrm{pose}}^s
+
\lambda_{\mathrm{act}}\mathcal{L}_{\mathrm{act}}^s
+
\lambda_{\mathrm{KL}}\mathcal{L}_{\mathrm{KL}}^s.
\label{eq:source_loss}
\end{equation}
Here, $\mathcal{L}_{\mathrm{pose}}^s$ is an L1 loss between the predicted relative positions and grasp states, $\widehat{\Delta\mathbf{p}}$ and $\hat{g}$, and their targets from Eq.~\eqref{eq:relative_pose}, and $\mathcal{L}_{\mathrm{act}}^s$ is an L1 loss between the predicted joint actions $\hat{\mathbf{a}}$ and the targets $\mathbf{a}_{t+1:t+K}^i$ of the robot sides; hats denote policy predictions. The action loss excludes human sides and is zero for $HH$ batches. $\mathcal{L}_{\mathrm{KL}}^s$ is the ACT conditional variational autoencoder regularization against a unit Gaussian. The coefficients $\lambda_{\mathrm{pose}}$, $\lambda_{\mathrm{act}}$, and $\lambda_{\mathrm{KL}}$ are fixed loss weights, set to 1, 1, and 10, respectively, in all experiments.

We combine the source losses as
\begin{equation}
\mathcal{L}
=
\frac{1}{|\mathcal{E}|}
\sum_{s\in\mathcal{E}}w_s\mathcal{L}_s,
\label{eq:total_loss}
\end{equation}
and update the shared policy with one backward pass and optimizer step. Shorter data loaders are cycled to match the
longest active loader. We set $w_s = 1$ for $s \in \{HH, RR\}$, and $w_M = n_M / \max_{s' \in \mathcal{E}} n_{s'}$ for mixed data, where $n_s$ is the number of batches in source $s$, so that recycled mixed demos contribute the same total weight per epoch as a single pass over the mixed dataset.

\begin{algorithm}[t]
\caption{Mixed-Embodiment Co-Training}
\label{alg:mixed_act}
\begin{algorithmic}[1]
\Require Active sources $\mathcal{E}\subseteq\{HH,M,RR\}$ with datasets $\mathcal{D}_s$, policy $\pi_\theta$, chunk length $K$, loss weights $\lambda_{\mathrm{pose}},\lambda_{\mathrm{act}},\lambda_{\mathrm{KL}}$, source weights $w_s$, learning rate $\eta$
\While{training}
    \State $\mathcal{L}\gets 0$
    \For{$s\in\mathcal{E}$}
        \State Sample batch $\mathcal{B}_s\sim\mathcal{D}_s$ with $K$-step targets
        \State $(\hat{\mathbf{a}},\,\widehat{\Delta\mathbf{p}},\,\hat{g},\,\mu,\sigma)\gets\pi_\theta(\mathcal{B}_s)$
        \State $\mathcal{L}_{\mathrm{pose}}^s\gets$ L1 on $\widehat{\Delta\mathbf{p}}$ and $\hat{g}$, both sides
        \State $\mathcal{L}_{\mathrm{act}}^s\gets$ L1 on $\hat{\mathbf{a}}$, masked to robot sides
        \State $\mathcal{L}_{\mathrm{KL}}^s\gets\mathrm{KL}\big(\mathcal{N}(\mu,\sigma^2)\,\|\,\mathcal{N}(0,I)\big)$ \Comment{ACT CVAE}
        \State $\mathcal{L}_s\gets$ Eq.~\eqref{eq:source_loss}
        \State $\mathcal{L}\gets\mathcal{L}+w_s\mathcal{L}_s$
    \EndFor
    \State $\mathcal{L}\gets\mathcal{L}/|\mathcal{E}|$
    \State $\theta\gets\theta-\eta\nabla_\theta\mathcal{L}$ \Comment{one optimizer step}
\EndWhile
\end{algorithmic}
\end{algorithm}

\smallskip
\noindent\textbf{Fine-tuning from human-only pretraining.}
The same policy and loss formulation supports fine-tuning from human-only pretraining. We first train on $\mathcal{D}_{HH}$, reset the optimizer, and continue training on either $\mathcal{D}_{RR}$ alone or both $\mathcal{D}_{M}$ and $\mathcal{D}_{RR}$. Both comparisons start from the same human-pretrained checkpoint.

\begin{figure}[!b]
\centering
\includegraphics[width=\linewidth]{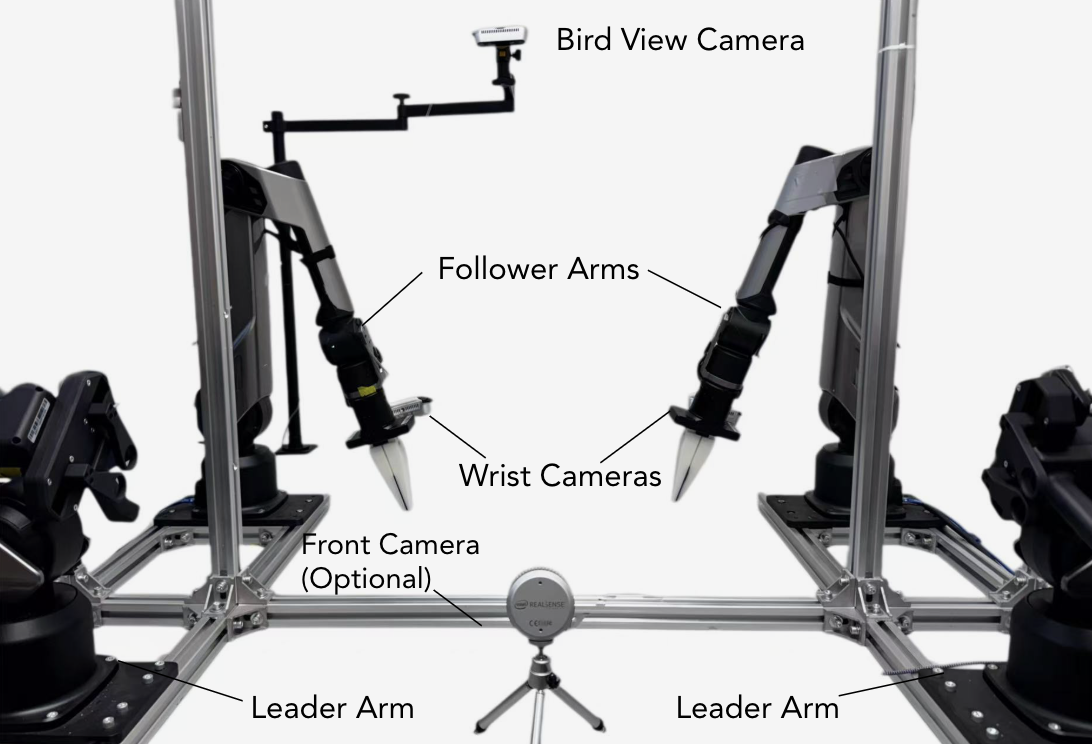}
\caption{\textbf{Data collection setup.}
Bimanual Galaxea A1 setup with two robot arms, a birds-eye-view RGB-D camera, wrist cameras, and a foot pedal. The robot arms are teleoperated through leader arms, while human hands are tracked using WiLoR and depth. All embodiments provide 3D positions and grasp states in the common frame $\mathcal{F}_0$; robot demonstrations additionally include joint states and wrist views.}
\label{fig:setup}
\end{figure}

\begin{figure*}[t]
\centering

\subfloat[Pick and Place]{%
    \includegraphics[width=0.24\textwidth,height=1.8in,keepaspectratio]{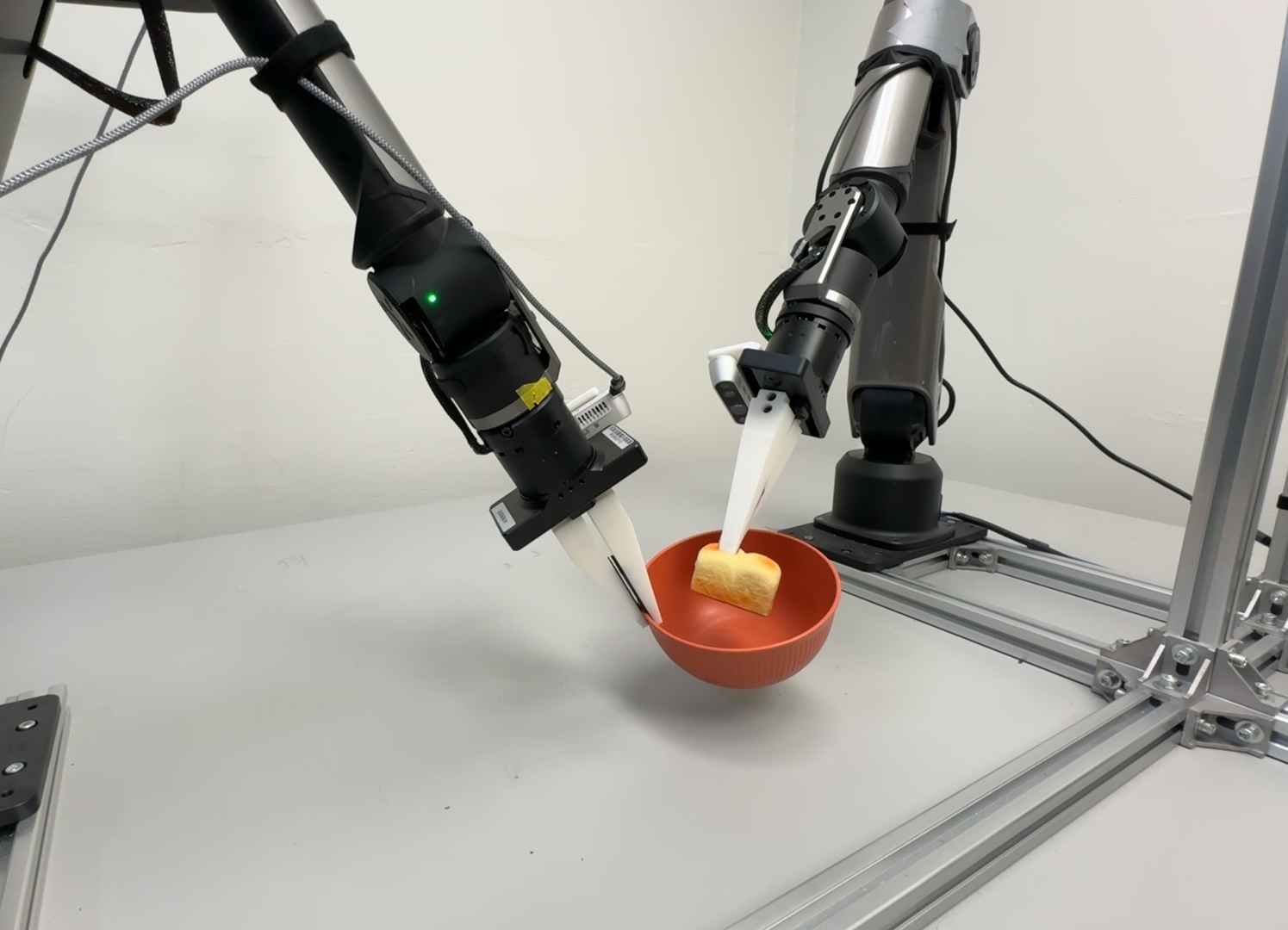}
}
\subfloat[Fold]{%
    \includegraphics[width=0.24\textwidth,height=1.8in,keepaspectratio]{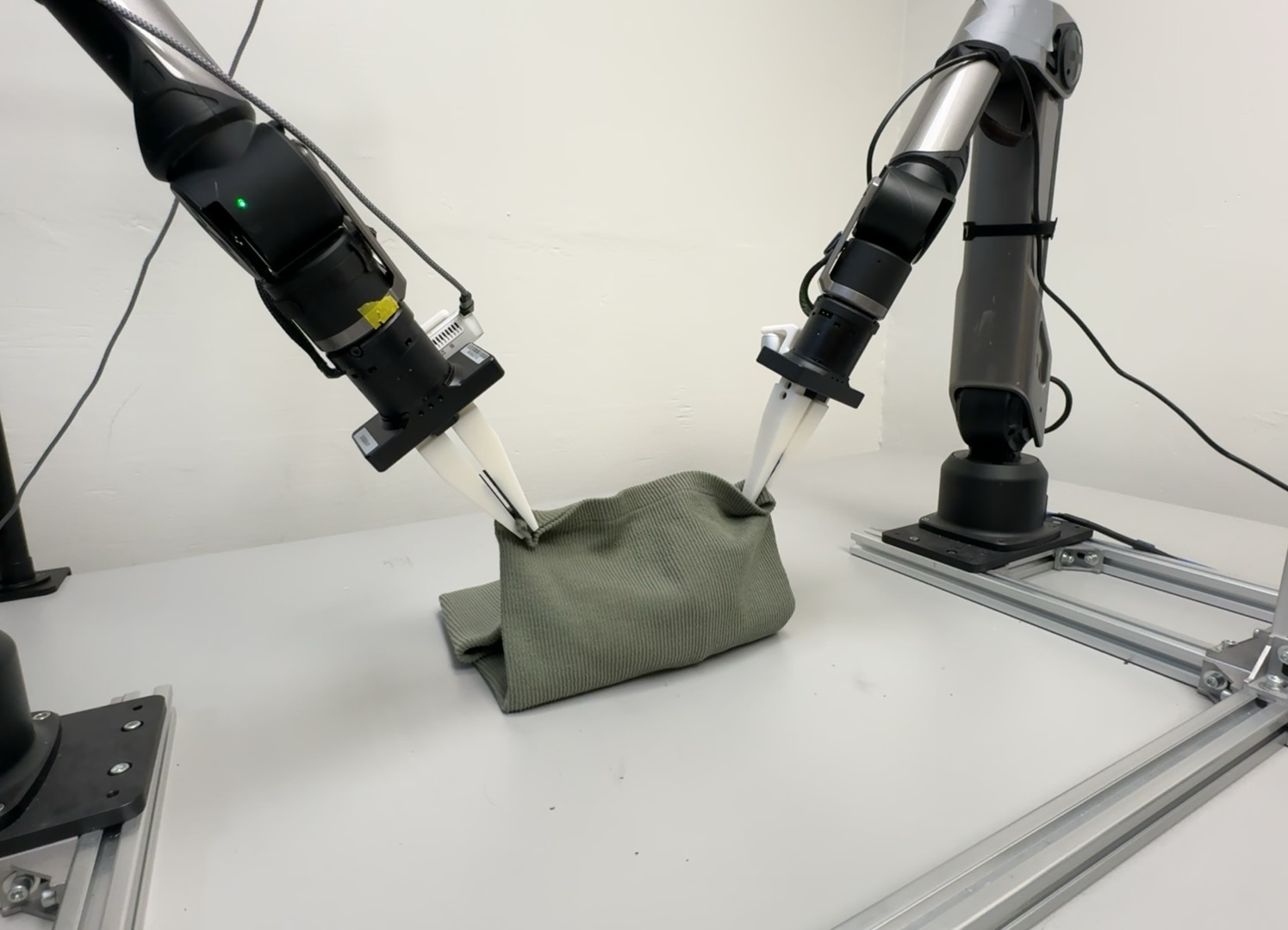}
}
\subfloat[Insertion]{%
    \includegraphics[width=0.24\textwidth,height=1.8in,keepaspectratio]{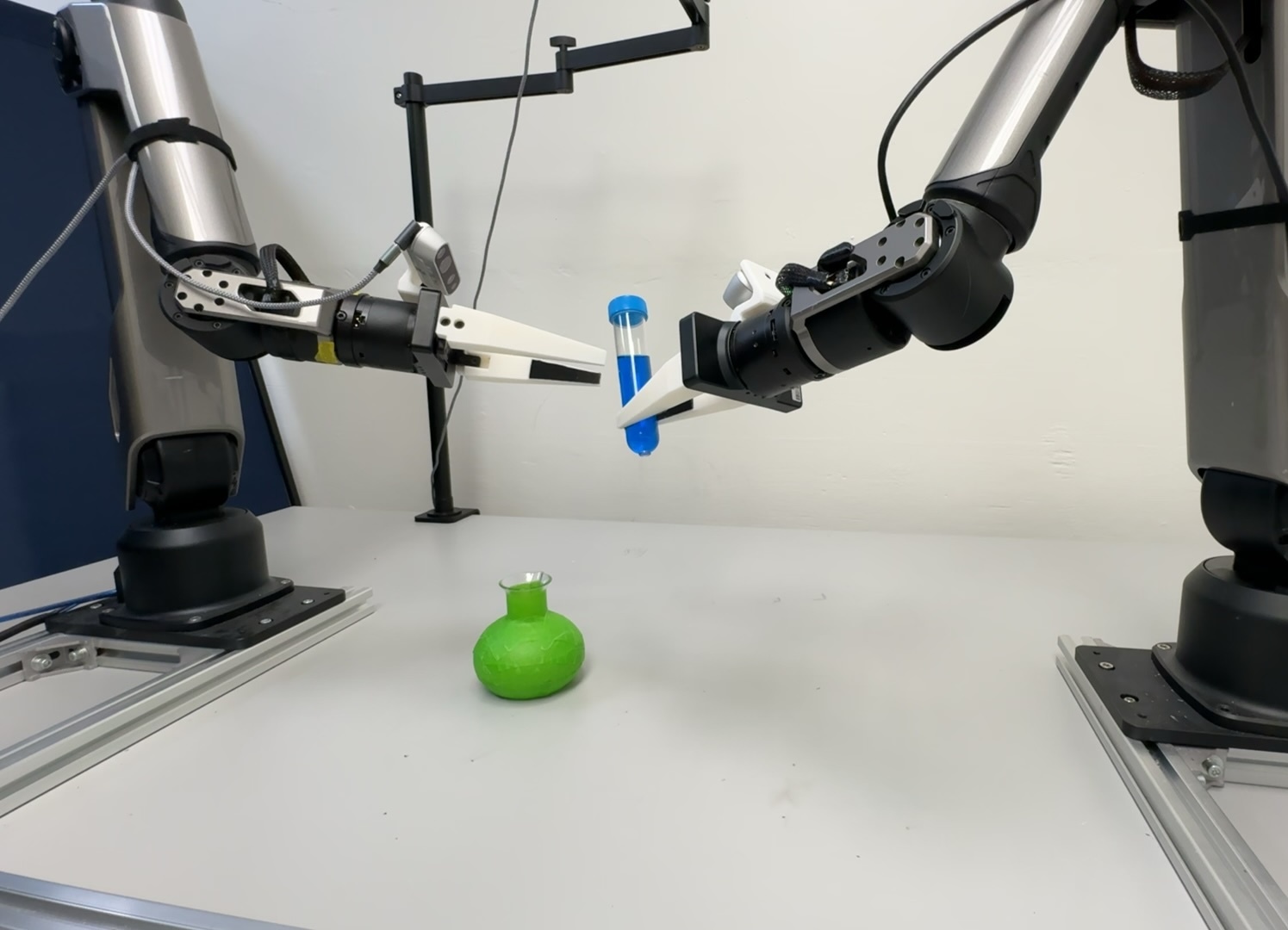}
    \includegraphics[width=0.24\textwidth,height=1.8in,keepaspectratio]{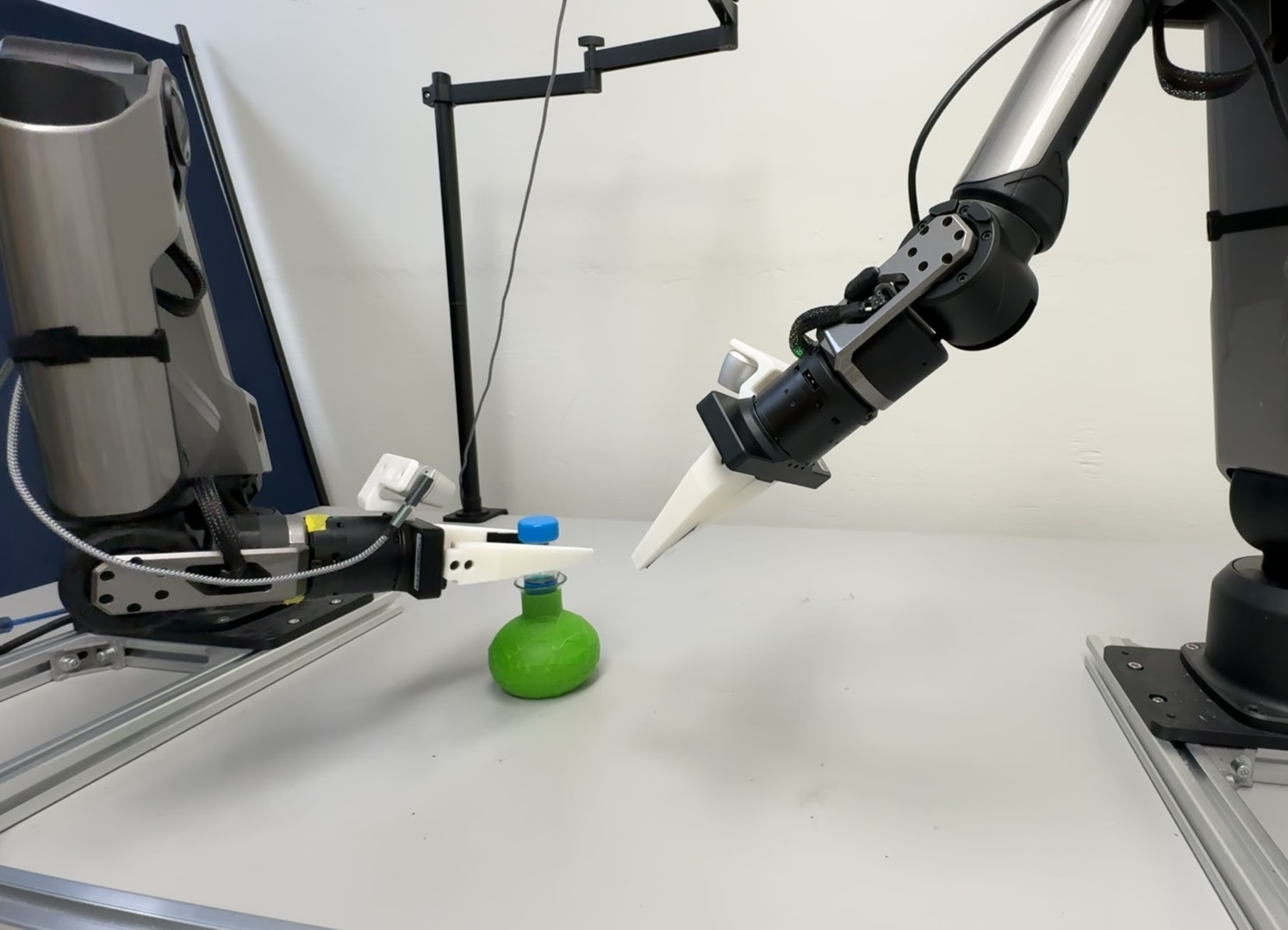}
}

\caption{\textbf{Evaluation tasks.}
(a)~\emph{Pick and Place}: grasp a bowl and drop a small object into it.
(b)~\emph{Fold}: grasp both edges of a shirt and complete one fold.
(c)~\emph{Insertion}: pick up a test tube, hand it over mid-air, and insert it into a tight-fitting beaker.}
\label{fig:tasks}
\vspace{-0.2cm}
\end{figure*}
\section{Results}

\subsection{Hardware Setup}

We conduct all experiments on a bimanual Galaxea A1 platform with two 7-degree-of-freedom (DoF) arms and grippers, shown in Fig.~\ref{fig:setup}. Robot demonstrations are collected through leader-arm teleoperation. The workspace is observed by a fixed birds-eye-view Intel RealSense RGB-D camera and two wrist-mounted cameras, with an additional fixed front-view camera used for the Insertion task. A foot pedal allows a single operator to control recording while interacting with the system.

\subsection{Tasks and Evaluation}

We evaluate on three real-world bimanual manipulation tasks (Fig.~\ref{fig:tasks}): \textbf{Pick and Place}, an object transport task; \textbf{Fold}, a deformable-object manipulation task requiring coordinated bimanual motion; and \textbf{Insertion}, a precision task involving a mid-air handover followed by insertion. Each policy is evaluated over 20 physical trials. A trial is counted as successful only if the full task is completed within three minutes.

\begin{figure*}[t]
\centering
\includegraphics[width=\textwidth]{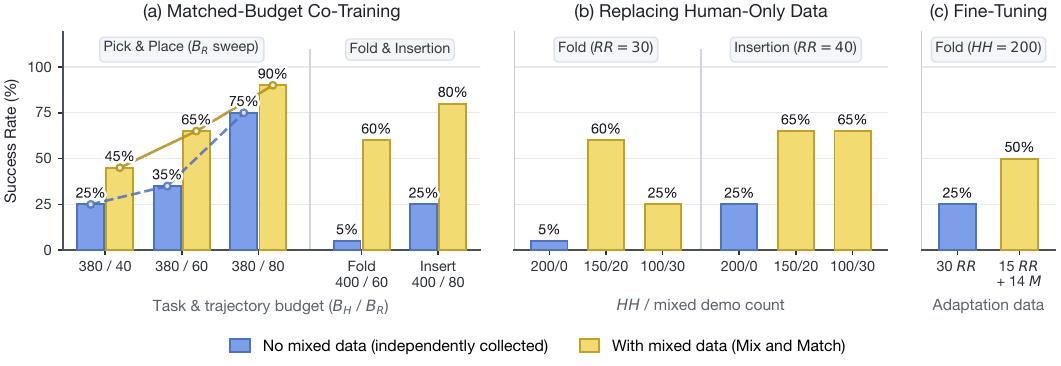}
\caption{\textbf{Real-robot success rates} over 20 trials per policy.
(a)~Matched-budget comparison between independently collected and mixed-embodiment demonstrations.
(b)~Replacing human-only demonstrations with mixed demonstrations while holding the number of $RR$ demonstrations fixed.
(c)~Fine-tuning a 200-$HH$ Fold checkpoint with either 30 $RR$ demonstrations or 15 $RR$ + 14 mixed demonstrations.}
\label{fig:results_ab}
\vspace{-0.2cm}
\end{figure*}

\subsection{Matched-Budget Mixed-Embodiment Co-Training}

Our main experiment tests whether mixed demonstrations provide additional value when the amount of human and robot experience is held fixed. Let $N_{HH}$, $N_{RR}$, and $N_M$ denote the number of human-only, robot-only, and mixed demonstrations, respectively. Since an $HH$ or $RR$ episode contains two trajectories from the same embodiment and a mixed episode contains one of each, we define
\begin{equation}
B_H = 2N_{HH}+N_M,\qquad
B_R = 2N_{RR}+N_M,
\label{eq:budgets}
\end{equation}
as the numbers of human and robot arm trajectories.

For each comparison in Fig.~\ref{fig:results_ab}(a), we replace 10 $HH$ and 10 $RR$ demonstrations with 20 mixed demonstrations. This keeps $B_H$, $B_R$, and the total number of episodes unchanged; only whether the human and robot trajectories are collected separately or within the same execution changes. Each mixed demonstration contributes exactly one human and one robot trajectory, so the exchange is balanced by construction and requires no reweighting of the remaining data. The comparison therefore isolates the pairing of embodiments from the quantity of experience.

\begin{table}[t]
\centering
\caption{Average demonstration duration in seconds.}
\label{tab:demo_duration}
\small
\begin{tabular}{lccc}
\hline
\textbf{Task} & \textbf{Human} & \textbf{Mixed} & \textbf{Robot} \\
\hline
Pick and Place & 13.44 & 21.62 & 28.68 \\
Fold           & 10.22 & 13.45 & 17.19 \\
Insertion      & 13.15 & 20.14 & 25.46 \\
\hline
\end{tabular}
\vspace{-0.2cm}
\end{table}

The exchanged demonstrations also contain similar amounts of recorded data (Table~\ref{tab:demo_duration}). For Pick and Place, their total duration changes from 421.2\,s to 432.4\,s ($+2.7\%$); for Fold, from 274.1\,s to 269.0\,s ($-1.9\%$); and for Insertion, from 386.1\,s to 402.8\,s ($+4.3\%$). At the fixed recording rate, the exchanged data therefore differ in frame count by at most $4.3\%$.

Introducing 20 mixed demonstrations improves success in every matched-budget comparison. The gains range from 15 to 55 percentage points, with an average improvement of 35 percentage points. On Pick and Place, we additionally fix the human trajectory budget at $B_H=380$ and vary the robot trajectory budget across $B_R \in \{40, 60, 80\}$. Across these settings, success improves from $25\%$ to $45\%$, $35\%$ to $65\%$, and $75\%$ to $90\%$, respectively.

Because these comparisons preserve both embodiment-specific trajectory budgets and the total number of episodes, the improvement cannot be explained by simply providing more human or robot trajectories. The difference is that mixed demonstrations observe human and robot behavior within the same task execution. A plausible explanation is that mixed episodes show the policy human and robot motion under the same task state, so the correspondence between the two embodiments is observed directly rather than inferred from separately collected data. The effect appears on all three tasks despite their different contact and coordination demands, which suggests that the benefit is not specific to a single task.

\subsection{Replacing Human-Only Demonstrations with Mixed Data}

We next test whether mixed demonstrations reduce the amount of human-only data required for robot learning. Unlike the matched-budget experiment above, here we keep the number of $RR$ demonstrations fixed while progressively replacing human-only demonstrations with a smaller number of mixed episodes (Fig.~\ref{fig:results_ab}(b)). This setting mirrors the practical situation in which robot data is the scarce resource and the open question is how much human data must accompany it. If mixed demonstrations carry information that human-only data lacks, a small number of them should be able to stand in for a larger number of human-only episodes.

On \textbf{Fold}, training with 200 $HH$ and 30 $RR$ demonstrations achieves $5\%$ success. Using 150 $HH$, 20 mixed, and 30 $RR$ demonstrations increases success to $60\%$. With only 100 $HH$, 30 mixed, and 30 $RR$ demonstrations, the policy reaches $25\%$, despite using substantially fewer human-only demonstrations and fewer total episodes than the baseline.

We observe a similar effect on \textbf{Insertion}. With 40 $RR$ demonstrations fixed, training with 200 $HH$ demonstrations yields $25\%$ success. Using 150 $HH$ and 20 mixed demonstrations increases success to $65\%$, while using 100 $HH$ and 30 mixed demonstrations also achieves $65\%$. These results show that mixed demonstrations can replace much of the human-only dataset while maintaining or improving robot performance.

\subsection{Fine-Tuning from Human Demonstrations}

We also evaluate mixed demonstrations as an adaptation signal from a human-pretrained policy (Fig.~\ref{fig:results_ab}(c)). On Fold, we first pretrain a policy on 200 $HH$ demonstrations. Fine-tuning this checkpoint with 30 $RR$ demonstrations reaches $25\%$ success, while fine-tuning with 15 $RR$ and 14 mixed demonstrations reaches $50\%$ success. On Pick and Place, neither configuration achieves full task success. However, the mixed-data policy successfully picks up the bowl in $70\%$ of trials, whereas the robot-only policy never does.

This result suggests that mixed demonstrations provide useful supervision when adapting a human-pretrained policy to robot control. During pretraining, the policy has seen only human wrists and has received no joint-action supervision, so fine-tuning must both introduce the robot action space and connect it to the visual features already learned. Mixed demonstrations may ease this transition because they present robot motion alongside the human motion the pretrained policy already understands, rather than asking the policy to bridge the two domains from robot-only data.

\subsection{Representation Analysis}

\begin{figure}[t]
    \centering
    \includegraphics[width=\columnwidth]{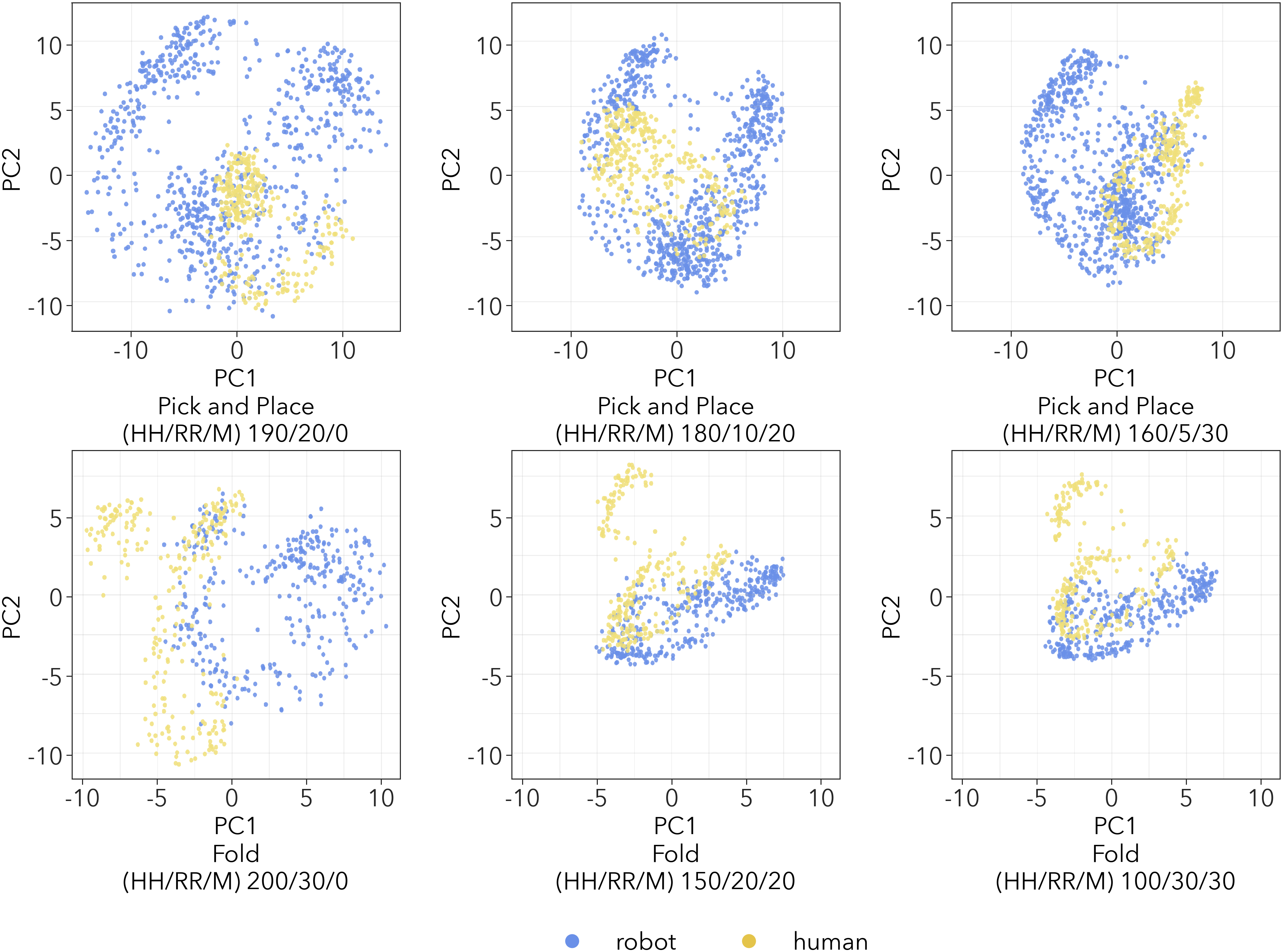}
    \caption{\textbf{PCA of encoder representations with increasing mixed data.}
    The same held-out human and robot demonstrations are passed through three Pick and Place checkpoints (top) and three Fold checkpoints (bottom) trained with different amounts of mixed data. Each point corresponds to one input frame projected from the encoder-memory representation.}
    \label{fig:pca}
    \vspace{-0.2cm}
\end{figure}

We examine how mixed-embodiment training affects the learned representation. The same held-out $HH$ and $RR$ demonstrations are passed through three Pick and Place checkpoints and three Fold checkpoints trained with increasing amounts of mixed data. Each point in Fig.~\ref{fig:pca} corresponds to one input frame, projected to two dimensions using principal component analysis (PCA) on the encoder-memory representation.

Without mixed data, human and robot frames occupy distinct regions of the representation space. As mixed data increases, the two distributions become less separated and increasingly overlap, consistent with mixed demonstrations connecting representations across embodiments. The trend is visible on both Pick and Place and Fold, whose checkpoints correspond to data compositions used in the preceding experiments. Without mixed data, the human frames also collapse into a compact cluster while the robot frames spread widely, whereas with mixed data the human frames distribute along the same regions as the robot frames. We note that this analysis is qualitative: the projection keeps only two principal components, so overlap in the projected space is suggestive rather than conclusive.

\subsection{Preliminary Exploration: Mixed-Embodiment Execution}

\begin{figure}[t]
\centering
\includegraphics[width=\columnwidth,keepaspectratio]{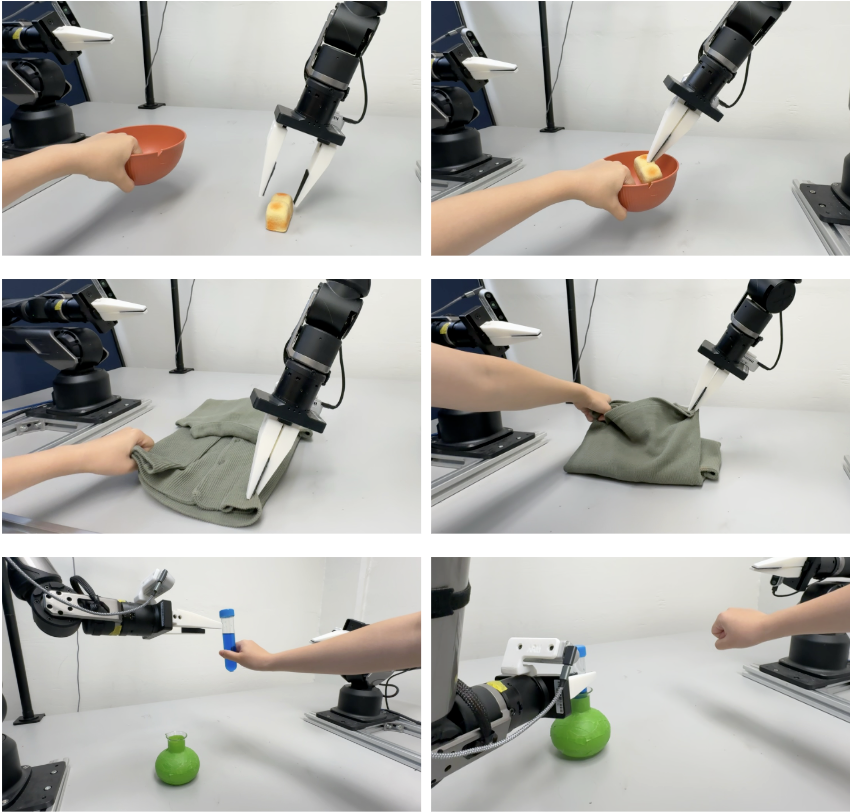}
\caption{\textbf{Preliminary mixed-embodiment execution.} The trained policy controls one robot arm while a human performs the complementary side of the task, without retraining. Shown as a qualitative illustration only.}
\label{fig:mixed_exec}
\vspace{-0.2cm}
\end{figure}

Because the policy is trained on $HR/RH$ data, it can also be deployed in a mixed configuration, with one robot arm executing its side of the task while a human performs the other (Fig.~\ref{fig:mixed_exec}). This turns the same policy into a human--robot collaborator without retraining or architectural changes. As a preliminary exploration, we ran 5 informal trials per task with a single experienced operator (an author) as the human partner. The policy completed the task 2 to 3 times out of 5 on each of the three tasks. We view this as an encouraging sign rather than a quantitative result, since the trial count is small and the partner is not an average user. Establishing whether mixed-embodiment data supports human--robot collaboration calls for a dedicated human-subject study.

\section{Limitations and Future Work}

Our experiments are conducted in a relatively controlled visual environment, and therefore do not yet establish transfer from arbitrary in-the-wild human videos. Extending mixed-embodiment training to more diverse human data could further increase the scalability of this approach.
Experiments use the same robot embodiment and manipulation platform. Whether the benefits of mixed-embodiment supervision transfer across robot morphologies remains an important direction for future work. Our shared Cartesian representation is also intentionally lightweight, richer signals such as orientation, contact, or force information may enable more dexterous and contact-sensitive tasks.
Finally, our primary objective is autonomous bimanual robot control. Our preliminary trials suggest that the same policy may also operate in mixed human--robot configurations, but establishing this would require a dedicated human-subject study. If confirmed, it would open directions beyond our setting, including learned human--robot collaboration, heterogeneous robot--robot cooperation, and general policies that operate across embodiment combinations.

\section{Conclusion}

We introduced mixed-embodiment demonstrations as an intermediate source of supervision between human-only and robot-only data for bimanual imitation learning. Our framework directly co-trains $HH$, $HR/RH$, and $RR$ demonstrations using a shared ACT policy, with relative pose prediction providing cross-embodiment supervision and robot joint actions grounding the policy in executable control. Mixed demonstrations are collected with the same hardware as teleoperated robot data. The resulting episodes are kept as a distinct data source rather than converted into synthetic robot data, preserving the human motion exactly as it was performed alongside the robot.

Our matched-budget experiments show that the value of mixed
demonstration data depends not only on its quantity, but also on how human and robot trajectories are paired: introducing mixed demonstrations consistently improves performance while preserving both marginal human and robot trajectory budgets. We further show that mixed data can maintain strong performance with substantially fewer human-only demonstrations and can improve
adaptation from a common human-pretrained policy. Together, these results suggest that physical cross-embodiment co-execution provides a useful bridge between scalable human demonstrations and robot-specific control.

\tiny
\bibliographystyle{IEEEtran}
\balance\bibliography{references}

\end{document}